\documentclass[runningheads]{llncs}
\usepackage[T1]{fontenc}
\usepackage{amsmath,amssymb,graphicx,array,tabularx,multirow,threeparttable}
\usepackage{tikz}
\usetikzlibrary{calc}
\usepackage[hidelinks]{hyperref}
\usepackage{bbding}
\usepackage{pifont}
\newcolumntype{C}[1]{>{\centering\arraybackslash\hspace{0pt}}m{#1}}
\newcolumntype{Y}{>{\centering\arraybackslash\hspace{0pt}}X}

\newcommand{\cell}[1]{\begin{tabular}[c]{@{}c@{}}#1\end{tabular}}
\begin{document}
\title{Federated LLM Personalization:
from Fine \\ Tuning to Non-Parametric Agent Adaptation}
\titlerunning{Federated LLM Personalization}

\author{}
\authorrunning{}
\institute{}
\author{Pengpeng Qiao$^1$ \and Hao Du$^1$ \and Bo Yan$^2$ \and Yang Cao$^1$}
\institute{$^1$Institute of Science Tokyo, Tokyo, Japan \\ $^2$Tsinghua University, Beijing, China \\ \email{ peng2qiao@gmail.com}}
\maketitle

\begin{abstract}
Personalizing large language models (LLMs) requires adapting them to the tasks, domains, and preferences of different users and institutions. Federated learning enables collaborative adaptation without pooling local training data, but a shared solution may not meet these different requirements. This survey examines how collaborative knowledge is incorporated into client-specific adaptations. We first review parameter-based fine-tuning under homogeneous and heterogeneous model settings, then extend the analysis to non-parametric agent adaptation through prompts, memory, and skills. Across these routes, we compare what is shared, what remains local, and how local information guides the use of collaborative knowledge. We distinguish transfer compatibility from personalization benefits, examining how shared knowledge is made useful within each client's model and execution environment. We also discuss datasets, evaluation settings, and baselines for assessing collaboration and personalization gains, together with their resource requirements and privacy evidence. Finally, we identify open challenges and discuss future directions for personalized federated models and agents.
\keywords{Personalized Federated Learning \and Large Language Models \and Parameter-Efficient Fine-Tuning \and LLM-Based Agents}
\end{abstract}

\section{Introduction}

Large language models (LLMs) support tasks such as question answering, text generation, and code completion, but their pretrained capabilities may not meet every user's or institution's needs~\cite{S09}. Institutions may require specialized domain knowledge, while users may prefer particular writing styles or levels of detail. Personalization therefore adapts model behavior to local tasks, domains, and preferences~\cite{B01}.

Fine-tuning is a common way to adapt pretrained LLMs to such requirements. Parameter-efficient fine-tuning (PEFT) methods, including LoRA, adapters, and prefix tuning, optimize a small set of parameters~\cite{P055,S04}. Federated learning enables clients to learn from distributed data while keeping their training data local~\cite{P053}. However, a common model may not retain the specialization needed for local tasks and preferences. Personalized federated LLM adaptation therefore uses collaborative knowledge while preserving the capabilities required by each client~\cite{P002,P003}.

\begin{figure}[t!]
\centering
\begin{tikzpicture}[x=1mm,y=-1mm,
  n/.style={rectangle,draw=black!60,line width=.35pt,fill=white,
    align=left,inner xsep=1mm,inner ysep=.8mm,font=\small},
  edge/.style={draw=black!60,line width=.4pt}]
\node[n,rotate=90,text width=80mm,align=center] (root) at (3,43.5)
  {Personalized Federated LLM Adaptation};
\node[n,text width=24mm] (pa) at (21.5,26.5)
  {Parameter-based\\adaptation \S\ref{sec:parameters}};
\node[n,anchor=west,minimum width=52mm,
      minimum height=8mm,inner xsep=.5mm,align=center]
      (na) at (8.5,77)
  {\mbox{Non-parametric agent adaptation \S\ref{sec:agents}}};
\node[n,text width=21mm] (ho) at (48,10)
  {Homogeneous\\fine-tuning\\\S\ref{sec:homogeneous}};
\node[n,text width=21mm] (he) at (48,43)
  {Heterogeneous\\fine-tuning\\\S\ref{sec:heterogeneous}};
\node[n,text width=28mm] (s1) at (79,0) {Shared-private\\parameter learning};
\node[n,text width=28mm] (s2) at (79,10) {Aggregation\\and fusion};
\node[n,text width=28mm] (s3) at (79,20) {Client-conditioned\\generation};
\node[n,text width=28mm] (s4) at (79,33) {Ranks and\\subspaces};
\node[n,text width=28mm] (s5) at (79,43) {Layers, modules,\\and experts};
\node[n,text width=28mm] (s6) at (79,53) {Heterogeneous\\backbones};
\node[n,text width=28mm] (s7) at (79,67) {Prompt\\optimization};
\node[n,text width=28mm] (s8) at (79,77) {Memory and\\retrieval};
\node[n,text width=28mm] (s9) at (79,87) {Tool and skill\\adaptation};
\node[n,text width=23mm] (r1) at (109.5,0)
  {\cite{P018,P003,P015,P004,P027}\\\cite{P017,P002,P086,P070,P028}};
\node[n,text width=23mm] (r2) at (109.5,10)
  {\cite{P009,P019,P007,P001}};
\node[n,text width=23mm] (r3) at (109.5,20)
  {\cite{P073,P024,P016}};
\node[n,text width=23mm] (r4) at (109.5,33)
  {\cite{P050,P051,N002}\\\cite{P052,P013,P049}};
\node[n,text width=23mm] (r5) at (109.5,43)
  {\cite{P031,P012,P075,P011,P010}};
\node[n,text width=23mm] (r6) at (109.5,53)
  {\cite{P080,P072,P074,P014}};
\node[n,text width=23mm] (r7) at (109.5,67)
  {\cite{P045,P037,P084,P083}};
\node[n,text width=23mm] (r8) at (109.5,77)
  {\cite{P041,P044,P040}};
\node[n,text width=23mm] (r9) at (109.5,87)
  {\cite{P038,P042}};
\draw[edge] (root.south) -- (8,43.5);
\draw[edge] (8,26.5) -- (8,77);
\draw[edge] (8,26.5) -- (pa.west);
\draw[edge] (8,77) -- (na.west);
\draw[edge] (pa.east) -- (35,26.5);
\draw[edge] (35,10) -- (35,43);
\draw[edge] (35,10) -- (ho.west);
\draw[edge] (35,43) -- (he.west);
\draw[edge] (ho.east) -- (62,10);
\draw[edge] (62,0) -- (62,20);
\foreach \k/\yy in {1/0,2/10,3/20}{\draw[edge] (62,\yy) -- (s\k.west);}
\draw[edge] (he.east) -- (62,43);
\draw[edge] (62,33) -- (62,53);
\foreach \k/\yy in {4/33,5/43,6/53}{\draw[edge] (62,\yy) -- (s\k.west);}
\draw[edge] (na.east) -- (62,77);
\draw[edge] (62,67) -- (62,87);
\foreach \k/\yy in {7/67,8/77,9/87}{\draw[edge] (62,\yy) -- (s\k.west);}
\foreach \k in {1,...,9}{\draw[edge] (s\k.east) -- (r\k.west);}
\end{tikzpicture}
\vspace{-0.6cm}
\caption{Overview of personalized federated LLM adaptation.}
\label{fig:taxonomy}
\vspace{-0.6cm}
\end{figure}
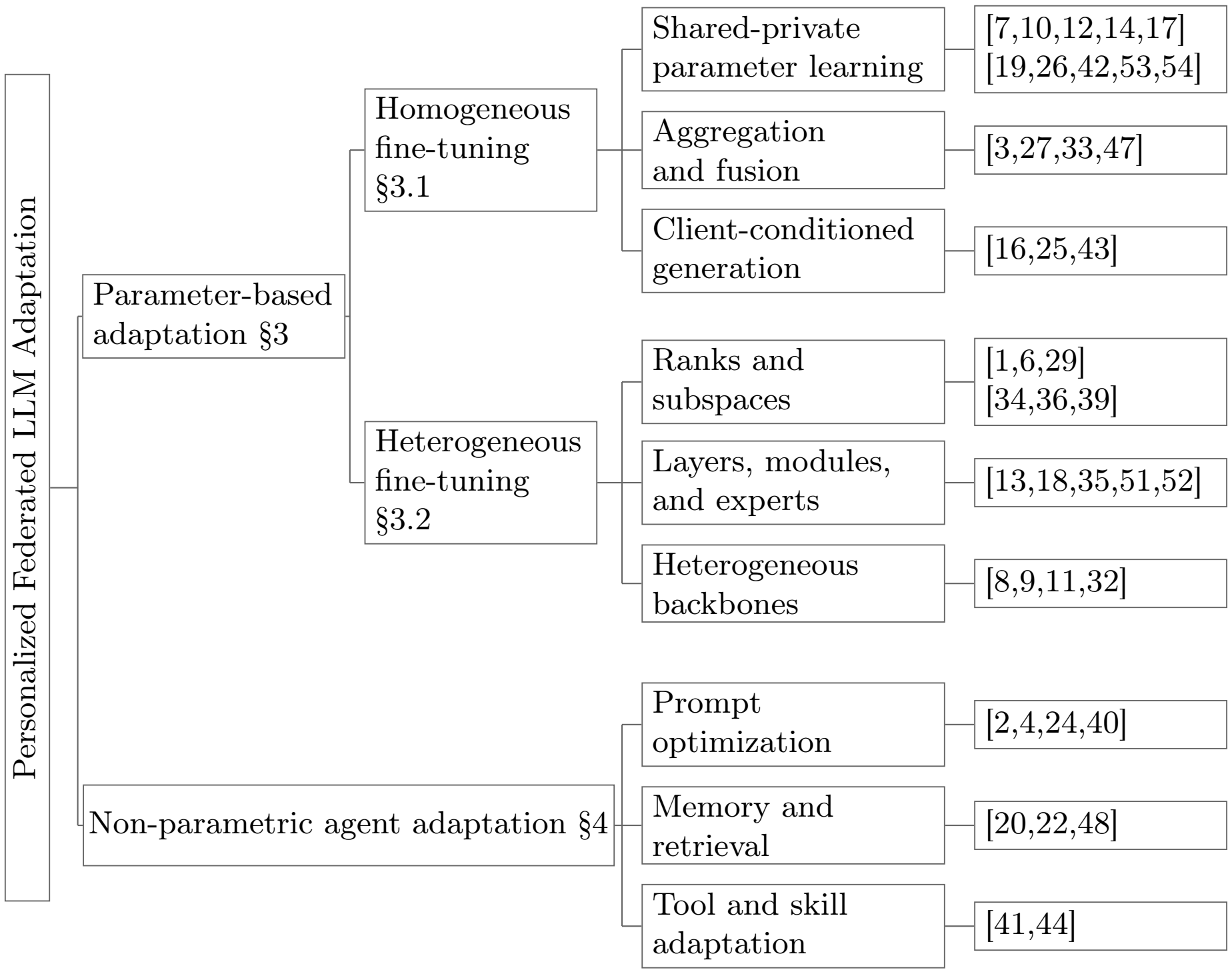

Parameter-based methods learn~\cite{P002}, combine~\cite{P007}, or generate client-specific parameters~\cite{P073} and select fine-tuning configurations~\cite{P010} under homogeneous or heterogeneous model settings. LLM-based agents extend adaptation to the instructions they follow, the experience they retain, and the procedures they execute. These components can be adapted collaboratively while the relevant model parameters remain fixed, through local instructions~\cite{P045}, private memory~\cite{P044}, and client-specific skills~\cite{P042}. This route supports adaptation when the deployed model cannot be updated and allows experience and procedures to be revised as local requirements change. In either route, exchanging knowledge does not determine how it should serve local needs~\cite{P037,P044}.

Existing surveys have reviewed federated LLM fine-tuning~\cite{S02}, federated LoRA~\cite{S03}, and federated PEFT~\cite{S04}, providing overviews of tuning methods, aggregation techniques, and heterogeneous training settings. Other surveys examine personalized LLMs~\cite{S09} and personalized federated intelligence~\cite{S01}, while Federated Agent Optimization~\cite{S06} studies collaboration across agent policies, memory, tools, and skills. Our survey connects these perspectives through a common question: \emph{how is knowledge gained through collaboration adapted to the tasks and preferences of individual clients?} We compare how such knowledge is incorporated into model parameters or external agent state, examining both the conditions required for transfer and the local decisions that determine its use. This perspective distinguishes support for heterogeneous participation from the mechanisms and evidence of personalization.

Following the taxonomy in Fig.~\ref{fig:taxonomy}, we first introduce essential background on LLM fine-tuning, LLM-based agents, and personalized federated adaptation. We then review fine-tuning under homogeneous and heterogeneous model settings before examining non-parametric agent adaptation through prompts, memory, tools, and skills. Within each category, we discuss how shared knowledge is adapted to local requirements and identify the strengths and limitations of the mechanisms involved. We bring these analyses together to compare the two adaptation routes and examine the datasets and evaluation practices used to assess personalization gains. Finally, we identify open challenges and discuss future directions for personalized federated LLM adaptation.

\section{Preliminaries}

\subsection{LLM Fine-Tuning}
Fine-tuning adapts a pretrained model using task-specific data. Full fine-tuning updates all pretrained parameters, whereas PEFT optimizes a smaller trainable set~\cite{S04}. LoRA represents a weight update as a low-rank product $\Delta W=BA$, where $A$ and $B$ are trainable factors~\cite{P055}. Adapters introduce trainable transformations inside the network, while prompt and prefix tuning optimize continuous vectors at the input or attention layers. These methods reduce trainable parameters but still require backbone computation.

The same PEFT method can support shared or client-specific adaptations. The \emph{fine-tuning method} specifies trainable components, whereas the \emph{personalization mechanism} determines how collaborative knowledge serves local requirements. We use the LoRA factor convention above throughout, although individual papers may differ.

\subsection{LLM-Based Agents}
An LLM-based agent selects actions from observations and may invoke tools. Its behavior depends on model parameters, instructions, retrieved information, memory, and reusable skills~\cite{S06}. Instructions guide execution; memory retains interaction information; skills encode workflows involving tools, code, or supporting files.

Agent optimization can update parameters or external components. Fed-SE fine-tunes adapters on selected trajectories~\cite{P036}, whereas FedRecAgent updates private memory with fixed LLM parameters~\cite{P044}. Here, non-parametric adaptation keeps the LLM and its adaptation parameters frozen while revising instructions, memory, or skills. Auxiliary training and separate fine-tuning stages are identified explicitly.

\subsection{Personalized Federated Adaptation}
Consider a client $i$ with a pretrained backbone $\theta_i^0$, trainable adaptation parameters $\phi_i$, external state $c_i$, and execution environment $e_i$. Given an input $x$, its response or action $\widehat y_i$ can be written as
\begin{equation}
\widehat y_i=F_{\theta_i^0,\phi_i}(x;c_i,e_i).
\label{eq:state}
\end{equation}
Here, $F$ denotes the client's model or agent; $c_i$ contains instructions, memory, and skills, while $e_i$ specifies tools, interfaces, and execution constraints. Personalized federated adaptation combines collaborative and local information to tailor $\phi_i$, $c_i$, or their use to local tasks and preferences. Local-only adaptation excludes collaboration; shared federated adaptation provides a common model or external resource.

Clients differ in data, models, resources, and execution environments. Data heterogeneity includes input distributions, tasks, styles, and preferences; model heterogeneity includes ranks, modules, and backbones. Resource heterogeneity concerns memory, computation, and communication budgets; environment heterogeneity concerns tools, interfaces, and framework constraints in $e_i$. These conditions affect both routes. Model access further constrains whether parameters can be updated; freezing them does not remove differences in capabilities or local requirements.

The taxonomy in Fig.~\ref{fig:taxonomy} follows the primary adapted object: parameters $\phi_i$ or external state $c_i$. Homogeneous fine-tuning assumes compatible backbone and adaptation configurations, while local data and parameter values may differ. Heterogeneous fine-tuning allows differences in ranks, modules, or backbones. Continuous prompt tuning and methods whose main adaptation trains retrieval components or document adapters remain parameter-based, even with a frozen generation backbone~\cite{P031,P033}.

\section{Personalized Federated LLM Fine-Tuning}
\label{sec:parameters}

Parameter-based adaptation incorporates collaborative knowledge into $\phi_i$ in Eq.~\ref{eq:state}, or its configuration and use. We review compatible configurations first, followed by heterogeneous ranks, modules, and backbones. The groups highlight design choices for local specialization that individual methods may combine.

\subsection{Homogeneous Fine-Tuning}
\label{sec:homogeneous}

Homogeneous methods use compatible backbones and fine-tuning configurations while allowing client-specific parameter values. Table~\ref{tab:homogeneous} compares models, trainable components, local differences, personalization mechanisms, costs, and privacy evidence.

\begin{table}[t!]
\centering\normalsize
\caption{Homogeneous Personalized Federated Fine-Tuning}
\label{tab:homogeneous}
\begin{threeparttable}
\setlength{\tabcolsep}{2pt}\renewcommand{\arraystretch}{1.14}
\begin{tabularx}{\linewidth}{|c|c|C{18mm}|c|c|Y|Y|c|}
\hline
\textbf{Cat.}&\textbf{Paper}&\textbf{Model}&\textbf{FT}&\textbf{Het.}&\textbf{\cell{Person.}}&\textbf{Cost}&\textbf{Priv.}\\\hline
\multirow[t]{7}{*}[-75.48pt]{3.1.1}
 & \cite{P002} & LLaMA2 & L & D
 & Dual LoRA & Two modules & \ding{55} \\\cline{2-8}
 & \cite{P003} & RoBERTa & L & D
 & Shared $A$; local $B_i$ & One-factor exchange & \ding{55} \\\cline{2-8}
 & \cite{P004} & \cell{RoBERTa\\ViT} & L & D
 & Shared $B$; local $A_i$ & Subspace correction & \ding{55} \\\cline{2-8}
 & \cite{P086} & \cell{CNN\\ViT} & A & D
 & Private adapter; Reg. & Public KD & DP \\\cline{2-8}
 & \cite{P017} & CLIP & P & D
 & Local prompt; OT & Prompt; OT & \ding{55} \\\cline{2-8}
 & \cite{P015} & Qwen2.5 & L & S
 & Author residual & Residual; encoder & \ding{55} \\\cline{2-8}
 & \cite{P028} & DistilGPT2 & L/A/H & Pr
 & Private adapter; heads & Adapter; heads & \ding{55} \\\hline
\multirow[t]{2}{*}[-12.91pt]{3.1.2}
 & \cite{P007} & Alpaca & L & D/T
 & Module fusion & Validation; search & \ding{55} \\\cline{2-8}
 & \cite{P001} & LLaMA & L & T
 & Input-based mixture & Dual LoRA; similarity & \ding{55} \\\hline
\multirow[t]{3}{*}[-30.13pt]{3.1.3}
 & \cite{P073} & \cell{Distil\\BERT} & A & D
 & Context generator & Generator training & \ding{55} \\\cline{2-8}
 & \cite{P016} & ViT & P/H & D
 & Prompt initialization & Generator; local FT & \ding{55} \\\cline{2-8}
 & \cite{P024} & \cell{CNN\\ViT} & L & D
 & Class-conditioned LoRA & Generator; descriptor & \ding{55} \\\hline
\end{tabularx}
\begin{tablenotes}[flushleft]\normalsize
\item[] *
\underline{L}: LoRA; \underline{A}: Adapter; \underline{P}: Prefix/Prompt; \underline{H}: heads;
 \underline{T}: task; \underline{S}: style; \underline{Pr}: preference; \underline{D}: data distribution;
\underline{Reg.}: regularization; \underline{OT}: optimal transport; \underline{KD}: knowledge distillation.
\underline{DP}: differential privacy;
\underline{\ding{55}}: no dedicated protection.
\end{tablenotes}
\end{threeparttable}
\vspace{-0.6cm}
\end{table}

\subsubsection{Shared-Private Parameter Learning.}

Shared-private methods separate jointly learned and client-specific parameters. Their main design choices concern where this boundary lies and how the two parts interact during training and inference.

\textbf{FDLoRA}~\cite{P002} maintains global and local LoRA modules and determines client-specific fusion coefficients using local examples after federated training. \textbf{FedMCP}~\cite{P070} introduces global and private adapters and uses a model-contrastive objective to distinguish their representations. \textbf{PerAda}~\cite{P086} regularizes a personalized adapter toward a shared adapter, which is improved on the server through distillation with public inputs. These methods illustrate different interactions between shared and local parameters: post-training fusion, representation separation, and training regularization.

The boundary can also be placed within a single low-rank module. \textbf{FedSA-LoRA}~\cite{P003} shares $A$ while retaining $B_i$ locally, whereas \textbf{FedPissa}~\cite{P004} shares $B$ and retains $A_i$, together with a subspace correction mechanism. With $A$ fixed, the rows of $B_iA$ lie in the row space of $A$; with $B$ fixed, the columns of $BA_i$ lie in the column space of $B$. The identity $BA=(BR)(R^{-1}A)$, valid for any invertible matrix $R$ of compatible dimensions, also shows that factor names alone do not establish universal roles for general and personalized knowledge. The sharing policy must be interpreted together with initialization, rank, and local optimization.

Continuous prompt learning offers another realization of shared-private adaptation. \textbf{FedOTP}~\cite{P017} coordinates global and local prompts through optimal transport, while \textbf{FedPGP}~\cite{P018} introduces a local low-rank prompt residual and constraints that retain pretrained generalization. Their principal evidence comes from visual classification.

The information retained locally also depends on the personalization objective. For language generation, \textbf{FAVoR}~\cite{P015} studies author-style preservation, and \textbf{FedPDPO}~\cite{P028} uses client-specific heads and a private bottleneck adapter for preference alignment. \textbf{FedVPA-GP}~\cite{P027} further models heterogeneous preferences through a federated mixture prior. These objectives extend personalization beyond local task accuracy.

\begin{remark}
The location of the shared-private boundary determines the degrees of freedom retained for local adaptation. Fusion, representation constraints, and regularization then determine how those local parameters interact with collaborative learning. The number of private parameters alone does not capture these differences.
\end{remark}

\subsubsection{Personalized Aggregation and Fusion.}

Personalized aggregation and fusion control which contributions are combined and how strongly they influence each client. A linear mixture of compatible weight updates can be expressed as $\Delta W_i(x)=\sum_j\alpha_{ij}(x)\Delta W_j$, where $j$ indexes candidate updates and the coefficients may depend on the client or current input. Other methods combine factors, prompts, or outputs. The choice of fusion object affects both optimization and deployment.

\textbf{pFedGPT}~\cite{P007} uses hierarchical Bayesian optimization to search for module-specific LoRA fusion weights, with multi-fidelity evaluation to reduce search cost. \textbf{FedTreeLoRA}~\cite{P009} instead organizes clients into layer-dependent sharing groups and learns a combination of cluster and external experts.

\textbf{FedDPA}~\cite{P001} performs instance-dependent combination at inference. It estimates the similarity between the current input and local examples, then adjusts the contribution of global and local adapters. In vision-language classification, \textbf{pFedMoAP}~\cite{P019} uses a local attention gate to combine text features produced by local and non-local prompt experts. These designs can respond to variation within one client's requests, while retaining a selection step at deployment. Some fixed mixtures of compatible weight updates can be materialized before inference.

\begin{remark}
The key distinctions are the information used and the stage at which a combination is chosen. Client-level decisions can be reused across requests, while input-dependent selection accommodates variation within a client. Therefore, its deployment cost depends on which features and candidate components must be evaluated.
\end{remark}

\subsubsection{Client-Conditioned Parameter Generation.}
Parameter generation learns $\phi_i=h_\omega(z_i)$, where $z_i$ is conditioning information and $\omega$ denotes generator parameters. This shared mapping produces client-specific parameters for direct use or as initializations for subsequent local adaptation.

\textbf{C2A}~\cite{P073} combines label distributions, contextual representations, and layer information to generate adapters. At inference, it replaces the label-distribution input with a uniform distribution while retaining contextual information. \textbf{pFedPG}~\cite{P016} generates personalized prompt initializations from learned client descriptors for subsequent local adaptation, while \textbf{HyperFLoRA}~\cite{P024} conditions low-rank adaptations on class information and considers clients unable to train locally. The latter two methods mainly provide visual-model evidence.

\begin{remark}
The conditioning information determines which client or task differences the generator can represent. Its availability at deployment, together with any subsequent local adaptation training, is therefore part of the adaptation setting. Generating parameters for a known client and adapting to an unseen client are different requirements.
\end{remark}

\subsection{Heterogeneous Fine-Tuning}
\label{sec:heterogeneous}

Heterogeneous fine-tuning allows different ranks, trainable configurations, or backbones, affecting what can be exchanged and returned. Some studies primarily establish compatibility; we distinguish this from tailoring adaptations to local tasks. Table~\ref{tab:heterogeneous} compares models, heterogeneity, transfer interfaces, client configurations, costs, and privacy evidence.

\begin{table}[t!]
\centering\normalsize
\caption{Heterogeneous Personalized Federated Fine-Tuning}
\label{tab:heterogeneous}
\begin{threeparttable}
\setlength{\tabcolsep}{2pt}\renewcommand{\arraystretch}{1.14}
\begin{tabularx}{\linewidth}{|c|c|C{18mm}|c|Y|Y|Y|c|}
\hline
\textbf{Cat.}&\textbf{Paper}&\textbf{Model}&\textbf{Het.}&\textbf{Transfer}&\textbf{\cell{Client\\config.}}&\textbf{Cost}&\textbf{Priv.}\\\hline
\multirow[t]{5}{*}[-53.62pt]{3.2.1}
 & \cite{P051} & PaLM2 & R
 & Padding; weights & Self-pruning & Rank pruning & \ding{55} \\\cline{2-8}
 & \cite{P049} & TinyLLaMA & R
 & Stacking & Supplied rank & Stacked-factor transfer & Sh \\\cline{2-8}
 & \cite{P050} & DataJuicer & R
 & Reconst.; SVD & Budget truncation & Dense SVD & \ding{55} \\\cline{2-8}
 & \cite{N002} & LLaMA2 & R
 & Basis alignment & Rank Prefix & Alignment; SVD & \ding{55} \\\cline{2-8}
 & \cite{P013} & \cell{RoBERTa\\LLaMA2} & R
 & Shared subspace & Directions; scales & SVD; projection & \ding{55} \\\hline
\multirow[t]{4}{*}[-42.96pt]{3.2.2}
 & \cite{P012} & \cell{mBERT\\LLaMA3} & L/R
 & Strategy generator & Layer ranks & Strategy learning & \ding{55} \\\cline{2-8}
 & \cite{P011} & LLM & M
 & Masked aggregation & Local mask & Search; pruning & \ding{55} \\\cline{2-8}
 & \cite{P010} & LLaMA3 & E
 & Expert mean & Expert subset & Embeddings; gate & MD \\\cline{2-8}
 & \cite{P075} & \cell{RoBERTa\\LLaMA2} & E
 & Cluster experts & Expert selection & Clustering; routing & \ding{55} \\\hline
\multirow[t]{3}{*}[-27.94pt]{3.2.3}
 & \cite{P074} & Mixed & B
 & Middle matrix & Local maps & Layer alignment & \ding{55} \\\cline{2-8}
 & \cite{P014} & Mixed & B
 & Common core & Weighted core & Proxy gradients & Au \\\cline{2-8}
 & \cite{P072} & \cell{LLaMA2\\GPT2} & B
 & Public logits & Local student & Queries; alignment & \ding{55} \\\hline
\end{tabularx}
\begin{tablenotes}[flushleft]\normalsize
\item[] * \underline{R}: rank; \underline{L}: layer; \underline{M}: mask; \underline{E}: experts; \underline{B}: backbone.
\underline{Reconst.}: reconstruction.
\underline{Sh}: rank-pair shuffling, not a formal privacy guarantee;
\underline{MD}: optional metric DP for uploaded embeddings;
\underline{Au}: empirical audit.
\underline{\ding{55}} follows Table~\ref{tab:homogeneous}.
\end{tablenotes}
\end{threeparttable}
\vspace{-0.3cm}
\end{table}

\subsubsection{Heterogeneous Ranks and Subspaces.}
For a weight matrix with dimensions $d_o\times d_{\rm in}$, client $i$ uses factors $B_i\in\mathbb{R}^{d_o\times r_i}$ and $A_i\in\mathbb{R}^{r_i\times d_{\rm in}}$. Unequal ranks prevent direct factor averaging, although all products $B_iA_i$ have the same external dimensions.

\textbf{HetLoRA}~\cite{P051} combines dimensional padding with local rank self-pruning and sparsity-weighted aggregation. Padding makes the factors compatible in shape, but their separate averages do not generally reproduce the average update. \textbf{FLoRA}~\cite{P049} stacks paired factors so that their product represents the weighted sum. For $K$ participating clients with nonnegative aggregation weights $p_i$, an equivalent form is $B_{\rm st}A_{\rm st}=\sum_{i=1}^{K}p_iB_iA_i$, where
$B_{\rm st}=[\sqrt{p_1}B_1,\ldots,\sqrt{p_K}B_K]$ and
$A_{\rm st}=[\sqrt{p_1}A_1^\top,\ldots,\sqrt{p_K}A_K^\top]^\top$.
The stacked width grows to $\sum_i r_i$, affecting the size of the global factors sent to clients.

\textbf{FlexLoRA}~\cite{P050} reconstructs the updates, aggregates them in weight space, and uses SVD to return approximations at the clients' rank budgets. \textbf{FedEx-LoRA}~\cite{P052} provides an equal-rank reference by correcting the residual of factor aggregation through an update to the backbone. These approaches clarify that faithful aggregation and rank-constrained redistribution are different operations.

\textbf{FedAbA}~\cite{N002} addresses basis consistency during aggregation, refactorization, and redistribution through reference-basis alignment and consistency-aware weighting. This concerns the factor representation and its subsequent use, rather than a requirement to align factors before summing reconstructed matrices. \textbf{FedRoRA}~\cite{P013} separates adaptation directions from learnable rank-wise magnitudes and uses client-specific projections and direction selection within a shared subspace. Consequently, equal-rank clients can receive different initializations according to their local updates, instead of receiving the same leading directions solely because their budgets match.

\begin{remark}
Aggregation fidelity, rank feasibility, and personalized redistribution are different objectives. Approximating a pooled update need not optimize each client's loss. A rank budget determines how much capacity a client can receive, but does not by itself identify which directions are most relevant to its task.
\end{remark}

\subsubsection{Layer, Module, and Expert Configurations.}
A parameter budget can be distributed across layers, sparse subsets, or experts. Structural adaptation changes where capacity is placed and which components are available to a client.

\textbf{FedP\textsuperscript{2}EFT}~\cite{P012} learns client-dependent, layer-wise rank strategies under a budget and then fine-tunes the resulting structure. Its generator produces a configuration, unlike the parameter generator in C2A~\cite{P073}. \textbf{PerFIT}~\cite{P011} expands the trainable space and searches for client-specific sparse configurations through pruning. Both methods make structural choices using local requirements, but introduce a strategy-learning or search stage that contributes to adaptation cost.

\textbf{FedAMoLE}~\cite{P010} assigns different LoRA expert subsets and uses a router compatible with these configurations. \textbf{FedLEASE}~\cite{P075} establishes LoRA experts through client grouping and combines assigned-expert training with adaptive selection. Expert allocation determines which knowledge a client receives and stores; input routing determines which part is active for a request. These decisions can affect communication, storage, and execution differently.

Structural adaptation can also target retrieval. \textbf{pFedRAG}~\cite{P031} combines shared and client-specific layers in a retrieval head above a frozen embedding backbone, adapting the personalized depth to local data and training performance. It changes the generator's input by training the retriever.

\begin{remark}
Configuration selection determines which components are available to a client, while input routing selects among them for a request. A small number of active experts can therefore coexist with a large stored expert pool. Available, trainable, and active component counts describe different resource requirements.
\end{remark}

\subsubsection{Heterogeneous Backbone Adaptation.}
Different hidden dimensions, layer structures, or tokenizers may remove direct correspondence between client parameters. The methods reviewed here construct a common parameter interface or use behavioral supervision to transfer knowledge across models.

\textbf{H\textsuperscript{2}Tune}~\cite{P074} introduces compatible middle matrices in a three-factor representation and learns cross-layer relationships, while preserving local mappings to each backbone. It also uses alternating optimization to separate shared and client-specific knowledge. \textbf{Co-LoRA}~\cite{P014} constructs a common low-rank interface and uses task-relevance information for personalized aggregation across heterogeneous multimodal clients. These designs retain the local backbone while providing a restricted parameter space for collaboration.

Knowledge distillation offers an alternative interface. \textbf{FedMKT}~\cite{P072} uses public inputs, token alignment, and selective bidirectional transfer between large and small language models. \textbf{FedCoT}~\cite{P080} uses perturbed inputs to obtain generated rationales, which are decoded locally for student training. These methods depend on the availability and coverage of transfer inputs, teacher quality, and output alignment.

\begin{remark}
The information exchanged during collaboration differs from the object adapted locally: predictions or text can transfer knowledge across models while recipients still update $\phi_i$. External state $c_i$ provides another adaptation target when the deployed LLM cannot be updated or local requirements call for revising retained experience. The next section examines how shared knowledge revises instructions, memory, and skills to meet local needs.
\end{remark}

\section{Non-Parametric Federated Agent Adaptation}
\label{sec:agents}

This section examines adaptation of external state $c_i$ in Eq.~\ref{eq:state} with the LLM and its adaptation parameters fixed~\cite{S06}, progressing from instructions to memory and executable skills. Prompt methods provide instruction-level foundations, with their evaluated scope stated separately; shared-state methods clarify where personalization is introduced. Table~\ref{tab:agents} compares adapted objects, sharing mechanisms, and client adaptation alongside models, costs, and privacy evidence. Additional parameter training is identified separately.

\begin{table}[t!]
\centering\normalsize
\caption{Non-Parametric Federated Agent Adaptation}
\label{tab:agents}
\begin{threeparttable}
\setlength{\tabcolsep}{2pt}\renewcommand{\arraystretch}{1.14}
\begin{tabularx}{\linewidth}{|c|c|C{17mm}|Y|Y|Y|Y|c|}
\hline
\textbf{Cat.}&\textbf{Paper}&\textbf{Model}&\textbf{\cell{Object}}&\textbf{Sharing}&\textbf{\cell{Adapt.}}&\textbf{Cost}&\textbf{Priv.}\\\hline
\multirow[t]{4}{*}[-38.59pt]{4.1}
 & \cite{P037} & LLaMA3.1
 & Discrete prompt
 & Concat.; summary
 & Shared prompt
 & Critique; eval.
 & \ding{55}  \\\cline{2-8}
 & \cite{P083} & LLaMA3.1
 & Discrete prompt
 & Token selection
 & Shared prompt
 & Edits; eval.
 & \ding{55} \\\cline{2-8}
 & \cite{P045} & LLM
 & Local prompt
 & Prompts; evidence; meta-prompts
 & History-guided edits
 & Execution; feedback
 & \ding{55}  \\\cline{2-8}
 & \cite{P084} & GPT
 & Prompt choice
 & Statistics; parameters
 & Local selection
 & Trials; estimator fitting
 & \ding{55}  \\\hline
\multirow[t]{3}{*}[-25.75pt]{4.2}
 & \cite{P040} & Gemini
 & Insight library
 & Trace distillation
 & Task-based selection
 & Calls; context
 & Au \\\cline{2-8}
 & \cite{P044} & Qwen3
 & Private memory
 & C-T-R knowledge
 & Memory-guided selection
 & Retrieval; edits
 & Au \\\cline{2-8}
 & \cite{P041} & GPT
 & Semantic memory
 & Knowledge units
 & Framework adaptation
 & Selection; edits
 & \ding{55}  \\\hline
\multirow[t]{2}{*}[-12.91pt]{4.3}
 & \cite{P038} & LLaMA3
 & Tool guide
 & Concatenation
 & Query-based retrieval
 & Retrieval; FT
 & \ding{55}  \\\cline{2-8}
 & \cite{P042} & Mixed
 & Skill library
 & Patches
 & Per-client updates
 & Calls; tests
 & Au \\\hline
\end{tabularx}
\begin{tablenotes}[flushleft]\normalsize
\item[] * \underline{C-T-R}: Condition-Transition-Reasoning.
\underline{Concat.}: concatenation; 
\underline{eval.}: candidate evaluation;
\underline{Au}: reported empirical privacy audit, not a formal guarantee; \underline{FT}: fine-tuning; \underline{\ding{55}} follows Table~\ref{tab:homogeneous}.
\end{tablenotes}
\end{threeparttable}
\end{table}

\subsection{Prompt and Instruction Optimization}

Prompt optimization revises discrete instructions using task outcomes, textual feedback, or candidate comparisons. Federated methods combine information from local optimization to improve instructions or prompt selections.

\textbf{FedTextGrad}~\cite{P037} studies instruction-level optimization in reasoning tasks, using textual feedback to revise local prompts and concatenation or summarization to combine them. Concatenation retains the contributed instructions but increases context length, while summarization may discard conditions relevant to a local task. \textbf{FedDTPT}~\cite{P083} searches discrete prompt tokens and uses semantic selection to construct a shared prompt, with evaluation on language understanding tasks. Both methods use local refinement to improve a common instruction; this should be distinguished from maintaining separate client-specific prompts.

\textbf{FedEHR-Agents}~\cite{P045} connects shared guidance to hospital-specific execution history. Local agents perform preprocessing and model development, revise instructions using historical memory and task feedback, and contribute refined prompts and structured modeling evidence for aggregation into meta-prompts. Each hospital combines this guidance with its retained experience for subsequent refinement. The prediction models are outputs of local agent execution; collaboration updates the modeling guidance used to produce them.

\textbf{FedPOB}~\cite{P084} coordinates prompt selection by sharing bandit statistics or estimator parameters. Clients select prompts from their own candidate pools for a common task. The underlying LLM remains fixed, while auxiliary linear reward or preference estimators are learned.

\begin{remark}
Sharing a prompt transfers an instruction; sharing meta-prompts transfers guidance for revising instructions; sharing quality information supports selection among candidates. Personalization depends on which of these decisions is conditioned on local feedback or history, and whether the shared information remains useful under the client's objective.
\end{remark}

\subsection{Memory and Retrieval Adaptation}

Memory adaptation determines which experiences remain available across interactions and how they are revised or removed. Retrieval selects information relevant to a current request. A shared library can support personalized behavior when its use depends on private history, preferences, or the client's environment. A separate knowledge base for every client is therefore unnecessary, but different query results alone are insufficient evidence of user-specific adaptation.

\textbf{FoT}~\cite{P040} aggregates abstracted local reasoning traces into a shared insight library, whose contents are selected according to current-task needs. \textbf{FedRecAgent}~\cite{P044} maintains private semantic memory of user preferences and decision memory of conditional choice tendencies. These memories guide retrieval and selection from a shared Condition-Transition-Reasoning knowledge bank. Its condition-transition structure retains alternative decision directions under similar behavioral contexts. The two designs therefore condition knowledge use on different information: the current task in FoT, and private decision history in FedRecAgent. The latter evaluates these mechanisms in recommendation.

\textbf{FedAgentKE}~\cite{P041} represents reusable knowledge through semantic units containing reasoning workflows, execution corrections, and framework metadata. It organizes these units into a shared pool and adapts retrieved guidance to the recipient's framework. This extends knowledge reuse beyond semantic relevance to whether the guidance is usable locally.

Related parameter-based methods include \textbf{FedMosaic}~\cite{P033}, which trains adapters encoding document knowledge and selects compatible components for a query, and \textbf{pFedRAG}~\cite{P031}, which adapts retrieval representations as discussed earlier.

\begin{remark}
Personalized retrieval depends on how shared experience is organized as well as on the local information used for selection. Merging entries with similar contexts can obscure different valid decisions, so consolidation should preserve the distinctions needed by the receiving client.
\end{remark}

\subsection{Tool and Skill Adaptation}

Tool knowledge describes callable capabilities and their conditions of use; skills can combine tool calls, code, and checks. Transferred procedures must preserve execution preconditions and may require modification for the recipient's environment $e_i$.

\textbf{FICAL}~\cite{P038} extracts local tool-use compendiums and aggregates them into shared guidance for retrieval-assisted execution. Its main collaborative object is external knowledge, although the experimental system also includes output-format training. \textbf{FederatedSkill}~\cite{P042} maintains client-specific skill libraries. Clients summarize experience as semantic patches, and a server-side evolution process uses client profiles and capabilities to produce recipient-specific updates while keeping execution-model parameters fixed.

\begin{remark}
Skill transfer requires both task relevance and compatibility with the recipient's capabilities and execution environment. Retrieving shared guidance adapts the information available for a request, while revising a local skill library changes the procedures retained for subsequent tasks. These mechanisms support different forms of adaptation and should be evaluated accordingly.
\end{remark}

\section{Comparative Analysis and Evaluation}

\subsection{Comparison of the Two Adaptation Categories}

Equation~\ref{eq:state} connects the two categories through the location of adaptation. Parameter-based methods construct or select $\phi_i$, whereas non-parametric agent methods revise $c_i$ or its use with the relevant LLM parameters fixed. Table~\ref{tab:adaptation_comparison} compares their personalization mechanisms and deployment requirements.

\begin{table}[t!]
\centering\normalsize
\caption{Comparison of the two adaptation categories}
\label{tab:adaptation_comparison}
\begin{threeparttable}
\setlength{\tabcolsep}{3pt}
\renewcommand{\arraystretch}{1.14}
\begin{tabularx}{\linewidth}{|C{24mm}|Y|Y|}
\hline
\textbf{Dimension}
& \textbf{Parameter-based fine-tuning}
& \textbf{Non-parametric agent adaptation} \\
\hline

Adapted object
& Adaptation parameters $\phi_i$
& Instructions, memory, or skills in $c_i$ \\
\hline

Access requirements
& Training or deployment of adapted parameters~\cite{P002,P024}
& Model inference and editable external state~\cite{P037,P042} \\
\hline

Client conditioning
& Local data or descriptors guide learning, fusion, generation,
or selection~\cite{P007,P073,P001}
& Local history and feedback guide state selection and
revision~\cite{P044,P042} \\
\hline

Transfer compatibility
& Compatible parameter interfaces or cross-model
supervision~\cite{P074,P072}
& Usable instructions; skills compatible with local tools
and interfaces~\cite{P041,P042} \\
\hline

Update and use costs
& Parameter learning, search, and possible inference-time
selection~\cite{P007,P001}
& State revision, retrieval, context processing, and
validation~\cite{P037,P042} \\
\hline
\end{tabularx}
\end{threeparttable}
\end{table}

External-state exchange reduces dependence on parameter alignment but still depends on the receiving model and execution environment~\cite{P041,P042}. Parameter-based agents can also learn across environments~\cite{P036}; the routes therefore do not correspond to separate types of heterogeneity. Making shared knowledge usable locally does not establish personalization benefits, which require comparison with local-only and shared alternatives. The routes can also be combined, with benefits assessed against the costs of adaptation and continued use.

\subsection{Metrics and Baselines}

Let $L_i$, $S_i$, and $P_i$ denote local-only, shared federated, and personalized federated alternatives for client $i$. For utility $U_i$ (higher is better) on the same client test distribution, define
\begin{equation}
G_i^{\rm coll}=U_i(P_i)-U_i(L_i),\qquad
G_i^{\rm pers}=U_i(P_i)-U_i(S_i).
\label{eq:gains}
\end{equation}
These measure gains over independent local adaptation and the specified shared alternative, respectively; they are not an additive causal decomposition. The shared alternative must be usable with the client's model, resources, and environment. The client-specific mechanism distinguishing $P_i$ from $S_i$ should be specified, since shared prompts or libraries can support personalized retrieval or editing. Shared adaptation followed by local fine-tuning provides an additional baseline, with its local-stage cost included.

Reports should specify the averaging rule and include client-level gains, lower-tail performance, negative transfer against a stated baseline, and uncertainty across seeds or partitions. Task competence, style preservation, and preference satisfaction should remain separate when they represent different objectives~\cite{P015,P028}. Adaptation to unseen clients should also be distinguished from retention of general capabilities. Shared-private comparisons should match trainable and deployed capacity where feasible and report remaining differences; fusion comparisons need comparable candidate pools and validation access. Task differences should vary independently of rank budgets, and stored, trainable, and active experts should be reported separately. For each agent client, comparisons should match the initial backbone, environment, available experience, and task stream, with comparable context and interaction budgets; realized trajectories may differ because of adaptation.

\subsection{Experimental Settings, Efficiency, and Privacy}

\textbf{FedLLM-Bench}~\cite{P089} covers federated instruction tuning and preference alignment, while \textbf{LaMP}~\cite{B01} provides profile-based personalization tasks without a federated protocol. \textbf{FedMABench}~\cite{P046} and \textbf{FedGUI}~\cite{P047} support federated GUI-agent evaluation. Studies should specify client units, participation, local adaptation, communication rounds, and separation of adaptation and test information. Evaluation should distinguish backbone from environment differences when attributing gains, and recorded GUI action prediction from complete-task execution. Sequential evaluation must exclude future interactions from both local and shared states. Efficiency includes client and server time, peak memory, bidirectional communication, stored state, inference latency, and model or tool calls. Costs should distinguish setup from recurring adaptation, maintenance, and inference. Compact adapters or patches need not reduce total execution cost proportionally.

Privacy evidence must identify the protected information and adversary. PerAda reports DP training; FedAMoLE considers perturbing expert-assignment embeddings; Co-LoRA uses sanitized gradients for relevance estimation~\cite{P086,P010,P014}. Memory and skill audits are limited to tested attacks and access conditions~\cite{P040,P044,P042}. Formal DP results, cryptographic protection, and empirical leakage tests should be reported separately. Keeping raw data local does not by itself protect every exchanged update or experience.

\section{Challenges and Future Directions}
\label{sec:challenges}

\subsection{Trustworthy Federated LLM Personalization}

Personalized methods adapt model parameters or external agent state to local preferences and experience~\cite{P028,P044,P042}. Safety evidence
for a shared model does not automatically extend to its use with private parameters, memory, or skills. Privacy protection must also account for information conveyed by shared updates and distilled experience. Future work should investigate how to retain the context needed for useful
transfer while limiting disclosure of sensitive client information. It should also develop local checks that assess shared contributions together with private states, while protecting the feedback used for collaborative decisions. Evaluation should assess safety and privacy alongside personalization gains, including whether protective measures unnecessarily reject benign requests or remove information needed for effective local adaptation.

\subsection{Personalized Federated Agent Evolution}

FedRecAgent and FederatedSkill already support adaptation through evolving memories and skills~\cite{P044,P042}. A broader challenge is to determine how shared experience should improve the agent as a whole. A task outcome does not directly indicate whether to revise a memory, modify a skill, or update model parameters. Future research should examine how execution feedback can guide this choice and whether an update to $\phi_i$ requires corresponding revisions to $c_i$. The value of transferred experience also needs to be reassessed during subsequent interactions. When its original conditions no longer hold, the system should revise that experience and address its effects on later adaptations.

\subsection{Federated Infrastructure for Personalization}

Personalized LLMs and agents require infrastructure that supports both adaptation and continued use. Small adapters and compact skill updates do not eliminate the cost of backbone execution. Future systems should consider each client's adaptation needs together with its resource budget, exploring how loading and recomputation can improve memory feasibility while retaining the chosen adaptation. They must also manage ongoing updates to private states while reusing shared resources where permitted. For agents, communication savings should be assessed against the cost of preparing and repeatedly using shared experience. Jointly scheduling local adaptation and task execution is therefore an important direction for reducing overall cost without sacrificing personalization.

\section{Conclusion}
In this survey, we reviewed personalized federated LLM adaptation through parameter-based fine-tuning and non-parametric agent adaptation. We compared how these routes incorporate shared knowledge into client-specific behavior, considering the receiving model and execution environment. We also summarized the datasets and evaluation practices used to assess personalization benefits. Based on this analysis, we identified limitations of existing approaches and discussed directions for future research.

\bibliographystyle{splncs04}
\bibliography{references}
\end{document}